\pdfoutput=1
\documentclass[conference]{IEEEtran}
\IEEEoverridecommandlockouts
\usepackage{cite}
\usepackage{amsmath,amssymb,amsfonts,amsthm}
\usepackage{mathtools}
\usepackage{graphicx}
\usepackage{booktabs}
\usepackage{multirow}
\usepackage{array}
\usepackage{textcomp}
\usepackage{bm}
\usepackage{placeins}
\usepackage{stfloats}
\usepackage{url}

\usepackage[hidelinks]{hyperref}

\graphicspath{{figures/}}

\newtheorem{theorem}{Theorem}

\theoremstyle{definition}

\theoremstyle{remark}

\newcommand{\LatentJoin}{\textup{\textsc{LatentJoin}}}
\newcommand{\CacheBlend}{\textup{\textsc{CacheBlend}}}
\newcommand{\HijackKV}{\textup{\textsc{HijackKV}}}
\newcommand{\Octopus}{\textup{\textsc{Octopus}}}
\providecommand{\R}{\mathbb{R}}

\begin{document}

\title{LatentJoin: Subspace RoPE-Phase Repair and Spectral Anomaly Governance for Fork-Join KV Reuse in Autonomous Network Agent Systems}

\author{\IEEEauthorblockN{Mohammed Kamran Syed\textsuperscript{1}, Anudeep Rentala\textsuperscript{2}, Somesh Rahul\textsuperscript{2},\\ Raghuram Malpe Pai\textsuperscript{3}, and Krishna Suman Dara\textsuperscript{3}}
\IEEEauthorblockA{\small\textsuperscript{1}IEEE Independent Researcher, Mountain House, CA 95391, USA (mohammedkamran.syed@ieee.org; ORCID: 0009-0009-9058-5375)\\
\textsuperscript{2}IEEE Independent Researchers, Fremont, CA 94538, USA (\{anudeep.rentala, someshrahul\}@ieee.org)\\
\textsuperscript{3}IEEE Independent Researchers, Sunnyvale, CA 94086, USA (\{raghuram.pai, krishna-suman.dara\}@ieee.org)}}

\maketitle

\begin{abstract}
Autonomous network and distributed-systems operations increasingly rely on fork-join multi-agent Large Language Model (LLM) workflows: parallel worker agents start from one shared incident prompt, inspect separate telemetry or configuration files, and merge their findings at a verifier node. Re-reading the merged context from raw tokens wastes compute, yet reusing precomputed Key-Value (KV) caches on Multi-Head Latent Attention (MLA) models raises three architecture, verification, and governance challenges. Shifting a worker branch in Rotary Position Embedding (RoPE) space breaks its earlier attention to the shared prompt and omits sibling attention. Existing repair methods such as CacheBlend unpack MLA's 512-dimensional cache vectors into per-head tensors, multiplying memory and network traffic by 8.89x (measured on 16-head DeepSeek-V2-Lite) and analytically up to 71.11x on 128-head DeepSeek-V3. Accepting remote KV caches also exposes the verifier to HijackKV poisoning, where hidden upstream directives steer decisions despite clean visible text. We present LatentJoin, a fork-join MLA architecture that repairs caches directly in compressed 512-dimensional space and enforces pre-load governance through a Spectral Latent-Cone Guard. Across 50 multi-agent triage and forensics tasks on DeepSeek-V2-Lite-Chat, LatentJoin speeds up single-node join Time-to-First-Token by 4.05x (4.28x on systems triage) while matching or beating CacheBlend in perplexity, KL divergence, and fact recall with 8.89x less KV memory. Over a live two-node TCP link, LatentJoin runs 6.38x faster than CacheBlend at 2K tokens and 10.41x faster at 4K tokens. Against standard, stealth, and scalar-damped adaptive HijackKV attacks, its Layer-3 Spectral Guard reduces attack success from 90\%--95\% to 0.0\% with 0.0\% false positives in 1.40~ms.
\end{abstract}


\section{Introduction}

Autonomous network management and large-scale systems engineering are moving from single-prompt assistants to parallel multi-agent architectures~\cite{antonopoulos2026agile6g,liu2025autonomous,huang2025wcnc}. When an incident occurs across a network fabric or storage cluster, a coordinator forks $K$ worker agents from one shared context $P$ (such as a topology registry, invariant rules, and alert ticket). Each worker $m \in \{1,\dots,K\}$ inspects a separate telemetry log, configuration file, or control table to produce branch $B_m$ conditioned on $P$. A lead verifier then reads the combined context $(P, B_1, \dots, B_K, V)$ to verify root causes and synthesize a remediation plan. Re-prefilling the combined context from raw tokens at the verifier discards the Key-Value (KV) caches the workers already computed and creates a severe Time-to-First-Token (TTFT) bottleneck.

Modern open-weight reasoning models, including DeepSeek-V2, DeepSeek-V3, and DeepSeek-R1~\cite{deepseekv2_2024,deepseekv3_2024,deepseekr1_2025}, replace standard Multi-Head Attention (MHA) with Multi-Head Latent Attention (MLA). Instead of storing separate key and value vectors for every head, MLA compresses each token into one shared 512-dimensional latent vector $c_i^{KV} \in \R^{d_c}$ ($d_c = 512$) and one 64-dimensional positional key $k_i^{R} \in \R^{d_R}$ ($d_R = 64$) for Rotary Position Embeddings (RoPE)~\cite{su2024roformer}. That compression shrinks KV memory and network payloads by $8.89\times$ to $71.11\times$ relative to per-head KV caches, making disaggregated KV transport across network nodes practical~\cite{qin2026mooncake,liu2025lmcache,liu2025serverlesspd}.

Reusing remote MLA caches at a fork-join verifier introduces three coupled failures spanning architecture, verification, and governance. First, mounting branch $B_m$ at offset $\Delta_m = \sum_{j<m} |B_j|$ via uniform RoPE shifting (as in \Octopus{}~\cite{sha2026octopus} and CanonicalMerge~\cite{baquero2026canonicalmerge}) preserves relative distances inside $B_m$, but each token in $B_m$ originally attended to $P$ at offset~0. Shifting $B_m$ forward by $\Delta_m$ distorts its cross-attention to $P$ and leaves out attention to earlier siblings $B_1,\dots,B_{m-1}$. Second, selective repair tools such as \CacheBlend{}~\cite{yao2025cacheblend} and EPIC~\cite{hu2024epic} assume isolated retrieval chunks ($P=\emptyset$) stored in per-head layouts. Running \CacheBlend{} on MLA forces decompression of $c_i^{KV}$ through \texttt{expand\_kv} into full per-head tensors, causing an $8.89\times$ to $71.11\times$ memory and wire blowup. Third, loading precomputed KV slabs from distributed worker nodes exposes the verifier to \HijackKV{} poisoning~\cite{zhang2026hijackkv,zhu2026stealthykv,ganesh2025narrative}, where a hidden adversarial prefix during branch execution steers the verifier's final decision over 90\% of the time while visible text stays completely clean.

\begin{figure*}[t]
\centering
\includegraphics[width=\textwidth]{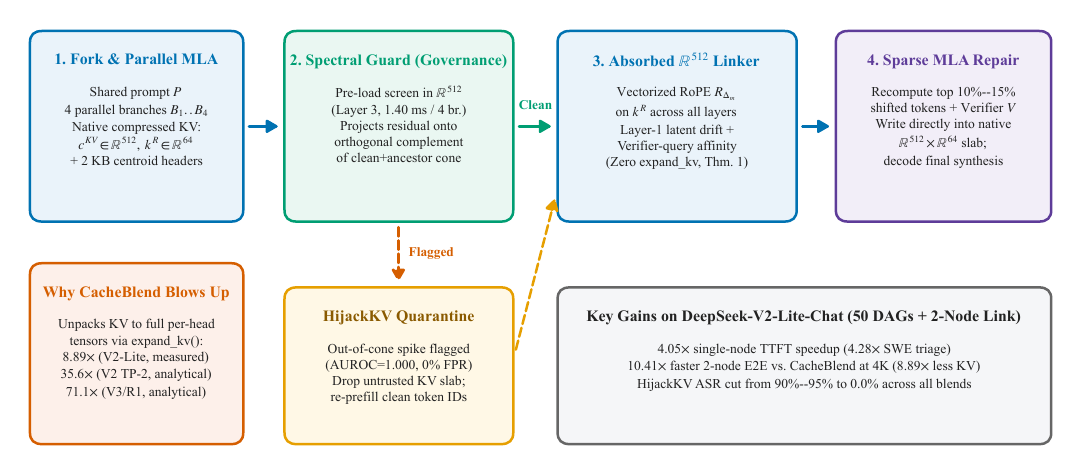}
\caption{Four-stage \LatentJoin{} architecture for autonomous fork-join MLA systems. Remote workers export compressed $\R^{512}\times\R^{64}$ KV slabs and 2~KB centroid headers. The Spectral Latent-Cone Guard enforces pre-load governance, quarantining poisoned slabs before HBM mount. Clean slabs undergo vectorized RoPE shifting and matrix-absorbed $\R^{512}$ selective repair without calling \texttt{expand\_kv}.}
\label{fig:arch}
\end{figure*}

We present \LatentJoin{}, a fork-join MLA architecture that addresses all three pillars of autonomous agentic network systems: compressed-space transport (architecture), selective RoPE-phase and cross-branch repair (verification), and pre-load spectral anomaly screening (governance). Figure~\ref{fig:arch} shows the four stages. Rather than unpacking branch caches into per-head tensors, \LatentJoin{} folds MLA's up-projection weights into the query path and aggregates values in $\R^{512}$ before projecting only the active repair tokens. Because $P$ and $B_1$ already sit at exact causal positions ($\Delta_1=0$), \LatentJoin{} skips them, rotates $k_i^R$ by $R_{\Delta_m}$ for branches $B_2,\dots,B_K$, scores Layer-1 drift weighted by verifier-query affinity in $\R^{512}$, and recomputes only the top 10\% to 15\% of shifted tokens together with $V$. Before loading any remote slab, a Spectral Latent-Cone Guard projects $\R^{512}$ residuals onto the orthogonal complement of a clean ancestor-augmented subspace and quarantines poisoned branches for clean re-prefill from their visible token IDs.

This paper makes four contributions:
\begin{enumerate}
    \item We prove algebraic equivalence between compressed $\R^{512}$ matrix-absorbed attention and expanded per-head MLA attention (Theorem~\ref{thm:subspace}), enabling selective fork-join repair with zero \texttt{expand\_kv} materialization and $8.89\times$ (measured, 16H) to $71.11\times$ (analytical, 128H) lower KV memory and network traffic.
    \item We introduce a pre-load Spectral Latent-Cone Guard in $\R^{512}$ (Theorem~\ref{thm:cone}) that removes Layer-0 token identity and shared-prompt context, blocking standard, interior-stealth, and scalar-damped adaptive \HijackKV{} attacks with 1.000 AUROC and 0.0\% false positives in 1.40~ms.
    \item We evaluate a live two-node disaggregated network testbed linking a 236~GiB remote Linux KV server to an Apple M5 Pro verifier running 16B DeepSeek-V2-Lite-Chat in FP16, measuring $6.38\times$ to $10.41\times$ end-to-end speedups over up-projected \CacheBlend{} at 2K and 4K tokens while documenting the 48~GB memory limit at 6K tokens.
    \item Across 50 multi-agent systems-triage and multi-hop forensics tasks, recompute sweeps (5\% to 25\%), component ablations, and adaptive \HijackKV{} evasion tests, we show that \LatentJoin{} beats \CacheBlend{} across every repair budget and eliminates attack success across all tested blending strengths.
\end{enumerate}

\section{Related Work}

\subsection{Agentic AI for Autonomous Network Systems}
Recent IEEE frameworks apply multi-agent LLMs to autonomous 6G service management, intent-based configuration, and performance diagnosis~\cite{antonopoulos2026agile6g,liu2025autonomous,huang2025wcnc}. These systems decompose complex network events into parallel diagnostic subtasks whose results must be verified before changing live configurations. On the serving infrastructure side, DistServe~\cite{zhong2024distserve}, Mooncake~\cite{qin2026mooncake}, LMCache~\cite{liu2025lmcache}, and ServerlessPD~\cite{liu2025serverlesspd} disaggregate prefill and decode or tier KV caches across remote RAM and RDMA links. \LatentJoin{} bridges these two lines by keeping cross-node KV transfers in MLA's compressed latent space while adding verification-grade cache repair and zero-trust governance at the verifier boundary.

\subsection{Non-Prefix KV Reuse and Parallel Branch Merging}
Prefix-caching engines such as vLLM~\cite{kwon2023vllm} and SGLang~\cite{zheng2024sglang} reuse KV blocks only along exact contiguous prefixes from position~0. Prompt Cache~\cite{gim2023promptcache} reuses modular segments via fixed positional templates. \CacheBlend{}~\cite{yao2025cacheblend} and EPIC~\cite{hu2024epic} recover cross-attention across concatenated chunks by recomputing 10\% to 20\% of tokens selected via Layer-1 KV discrepancy, but assume unconditioned chunks ($P=\emptyset$) and per-head KV layouts that trigger an $8.89\times$--$71.11\times$ blowup on MLA. Parallel branch mergers such as CanonicalMerge~\cite{baquero2026canonicalmerge} and \Octopus{}~\cite{sha2026octopus} mount branches with monotonic RoPE offsets at zero recompute cost, but leave ancestor phase drift and sibling cross-attention unrepaired.

\subsection{KV Cache Poisoning and Governance}
\HijackKV{}~\cite{zhang2026hijackkv}, stealthy reasoning-cache poisoning~\cite{zhu2026stealthykv}, and KV narrative manipulation~\cite{ganesh2025narrative} show that untrusted KV providers can condition benign text on hidden directives to hijack downstream outputs with over 90\% success while leaving visible text clean. Prior KV linkers (\CacheBlend{}, EPIC, \Octopus{}) perform no integrity check on incoming caches. Table~\ref{tab:gap} contrasts \LatentJoin{} against prior systems across architecture, verification, and governance capabilities.

\begin{table}[t]
\centering
\caption{Comparison of KV Reuse Linkers Across Architecture, Verification, and Governance Axes.}
\label{tab:gap}
\setlength{\tabcolsep}{2.5pt}
\scriptsize
\begin{tabular}{lcccc}
\toprule
\textbf{System} & \textbf{MLA ($\R^{512}$)} & \textbf{Fork-Join} & \textbf{Repair} & \textbf{Guard} \\
\midrule
vLLM / SGLang~\cite{kwon2023vllm,zheng2024sglang} & \checkmark & Prefix only & $\times$ & $\times$ \\
\CacheBlend{}~\cite{yao2025cacheblend} & $\times$ (expand) & $\times$ ($P=\emptyset$) & \checkmark & $\times$ \\
\Octopus{}~\cite{sha2026octopus} & \checkmark & Offset only & $\times$ & $\times$ \\
\textbf{\LatentJoin{} (Ours)} & \textbf{\checkmark} & \textbf{\checkmark} & \textbf{\checkmark} & \textbf{\checkmark} \\
\bottomrule
\end{tabular}
\end{table}

\section{LatentJoin Architecture, Verification, and Governance}

\subsection{MLA Fork-Join System Model}
Consider an $L$-layer MLA Transformer with $H$ attention heads, non-positional key dimension $d_{\text{nope}}$, value dimension $d_v$, decoupled RoPE dimension $d_R$, and compressed latent rank $d_c$. At layer $l \in \{0,\dots,L-1\}$, token $i$ with normalized hidden state $h_i^{(l)}$ yields a compressed content latent $c_i^{KV,(l)} \in \R^{d_c}$ and positional key $k_i^{R,(l)} \in \R^{d_R}$:
\begin{equation}
\begin{aligned}
    c_i^{KV,(l)} &= \mathrm{RMSNorm}\!\left(W^{DKV,(l)} h_i^{(l)}\right), \\
    k_i^{R,(l)} &= R_i W^{KR,(l)} h_i^{(l)},
\end{aligned}
\end{equation}
where $R_i \in \mathrm{SO}(d_R)$ is the RoPE/YaRN rotation matrix for position $i$~\cite{su2024roformer,peng2023yarn}. Standard MLA expansion (\texttt{expand\_kv}) reconstructs per-head keys and values using $W^{UK,(l)} \in \R^{H d_{\text{nope}} \times d_c}$ and $W^{UV,(l)} \in \R^{H d_v \times d_c}$:
\begin{equation}
    k_i^{C,(l,h)} = W^{UK,(l,h)} c_i^{KV,(l)}, \qquad
    v_i^{(l,h)} = W^{UV,(l,h)} c_i^{KV,(l)}.
\end{equation}

In a $K$-branch autonomous workflow, shared prompt $P$ occupies positions $[0, L_P - 1]$. Each worker $m \in \{1,\dots,K\}$ executes independently on $[P, B_m]$ and exports compressed slices $(C_{B_m}^{(l)}, K_{B_m}^{R,(l)})$ at local positions $[L_P, L_P + L_{B_m} - 1]$. When the verifier concatenates $(P, B_1, \dots, B_K)$, branch $B_m$ shifts to global positions $[L_P + \Delta_m, L_P + \Delta_m + L_{B_m} - 1]$ with $\Delta_m = \sum_{j=1}^{m-1} L_{B_j}$. Because $P$ and $B_1$ have $\Delta_1 = 0$ and no missing predecessors, their cached latents are exact. For $m \ge 2$, rotating $k_i^{R,(l)}$ by $R_{\Delta_m}$ restores exact intra-branch distances $(i+\Delta_m)-(j+\Delta_m) = i-j$, but leaves two errors in $c_i^{KV,(l)}$ for $l \ge 1$: cross-attention from $B_m$ back to $P$ was computed at distance $i-p$ rather than $i+\Delta_m-p$ (bipartite ancestor phase drift), and cross-attention from $B_m$ to earlier siblings $B_1,\dots,B_{m-1}$ was absent.

\subsection{Architecture: Matrix-Absorbed Compressed Attention (Theorem 1)}
To repair shifted tokens without decompressing cached slabs via \texttt{expand\_kv}, \LatentJoin{} absorbs $W^{UK,(l,h)}$ into the query path and delays $W^{UV,(l,h)}$ until after attention aggregation.

\begin{theorem}[Subspace Equivalence and KV Bandwidth Ratio]\label{thm:subspace}
For any query $q_t^{(l,h)} = [q_t^{C,(l,h)};\, q_t^{R,(l,h)}]$ attending to $N$ cached MLA pairs $\{(c_i^{KV,(l)}, k_i^{R,(l)})\}_{i=1}^N$, let $\tilde{q}_t^{(l,h)} = (W^{UK,(l,h)})^\top q_t^{C,(l,h)} \in \R^{d_c}$. Then:
\begin{enumerate}
    \item The compressed-space logits and head outputs,
    \begin{align}
        s_{t,i}^{(l,h)} &= \frac{1}{\sqrt{d_k}}\!\left(\langle \tilde{q}_t^{(l,h)}, c_i^{KV,(l)} \rangle + \langle q_t^{R,(l,h)}, k_i^{R,(l)} \rangle\right), \\
        o_t^{(l,h)} &= W^{UV,(l,h)} \sum_{i=1}^{N} \mathrm{softmax}_i\!\left(s_{t,\cdot}^{(l,h)}\right) c_i^{KV,(l)},
    \end{align}
    are algebraically identical in exact arithmetic to expanded MLA attention using \texttt{expand\_kv}.
    \item Storing and transferring compressed slabs $(c_i^{KV,(l)}, k_i^{R,(l)})$ reduces KV HBM footprint and wire traffic relative to up-projected KV caching by
    \begin{equation}\label{eq:comp_ratio}
        \rho_{\mathrm{KV}} = \frac{H (d_{\text{nope}} + d_R + d_v)}{d_c + d_R}.
    \end{equation}
\end{enumerate}
\end{theorem}

\begin{proof}
For the content logit, $\langle q_t^{C,(l,h)}, W^{UK,(l,h)} c_i^{KV,(l)} \rangle = (q_t^{C,(l,h)})^\top W^{UK,(l,h)} c_i^{KV,(l)} = \langle \tilde{q}_t^{(l,h)}, c_i^{KV,(l)} \rangle$. Let $\alpha_{t,i}^{(l,h)} = \mathrm{softmax}_i(s_{t,\cdot}^{(l,h)})$. By linearity, $\sum_{i=1}^N \alpha_{t,i}^{(l,h)} (W^{UV,(l,h)} c_i^{KV,(l)}) = W^{UV,(l,h)} \sum_{i=1}^N \alpha_{t,i}^{(l,h)} c_i^{KV,(l)}$. Each token-layer stores $d_c + d_R$ scalars natively versus $H(d_{\text{nope}} + d_R + d_v)$ scalars after \texttt{expand\_kv}, giving~\eqref{eq:comp_ratio}.
\end{proof}

For DeepSeek-V2-Lite ($H=16, d_{\text{nope}}=d_v=128, d_c=512, d_R=64$), \eqref{eq:comp_ratio} gives $\rho_{\mathrm{KV}} = 5120 / 576 = 8.89\times$. For DeepSeek-V2 TP-2 ($H=64$) and DeepSeek-V3/R1 ($H=128$), $\rho_{\mathrm{KV}}$ reaches $35.56\times$ and $71.11\times$.

\subsection{Verification: $\R^{512}$ Drift and Verifier-Affinity Repair}
Because $P$ and $B_1$ have $\Delta_1 = 0$, \LatentJoin{} runs Layer~0 only on shifted branches $B_2,\dots,B_K$ and verifier $V$, attending against the mounted compressed slab. At the input to Layer~1, it computes fresh compressed latents $(\hat{c}_i^{KV,(1)}, \hat{k}_i^{R,(1)})$ for shifted tokens and measures exact $\R^{512}$ bipartite latent drift:
\begin{equation}\label{eq:drift}
    \delta_i = \left\|\hat{c}_i^{KV,(1)} - c_i^{KV,(1)}\right\|_2 + \tfrac{1}{2}\left\|\hat{k}_i^{R,(1)} - R_{\Delta_m} k_i^{R,(1)}\right\|_2.
\end{equation}
Because verifier accuracy depends most on clauses queried by $V$, \LatentJoin{} weights $\delta_i$ by absorbed verifier-query affinity in $\R^{512}$:
\begin{equation}\label{eq:vweight}
\begin{aligned}
    w_i^{(V)} &= \max_{h, q \in V} \mathrm{softmax}_i\!\left(\frac{\langle \tilde{q}^{(1,h)}, \hat{c}_i^{KV,(1)} \rangle}{\sqrt{d_k}}\right), \\
    \mathcal{S}_i &= \delta_i \left(1 + \lambda \frac{w_i^{(V)}}{\bar{w}^{(V)}}\right),
\end{aligned}
\end{equation}
with $\lambda = 0.65$, followed by a 3-token span filter ($\tilde{\mathcal{S}}_i = \mathcal{S}_i + 0.45\mathcal{S}_{i-1} + 0.25\mathcal{S}_{i+1}$). \LatentJoin{} commits the fresh Layer-1 latents for all shifted tokens, selects the top $r\%$ (10\% or 15\% of total branch tokens) by $\tilde{\mathcal{S}}_i$, and propagates only those active tokens plus $V$ through the remaining 26 Mixture-of-Experts (MoE) MLA layers, scattering refreshed latents in place.

\subsection{Governance: Spectral Latent-Cone Guard (Theorem 2)}
In a \HijackKV{} attack on MLA~\cite{zhang2026hijackkv}, a compromised worker keeps visible token IDs $B_m$ and Layer-0 latents $C_{B_m}^{(0)}$ clean while injecting hidden-prefix steering into deeper layers $l \ge 1$. Because Layer~0 captures context-free token identity, the contextual shift at audit layer $l$ is the residual $\Delta_{B_m}^{(l)} = C_{B_m}^{(l)} - C_{B_m}^{(0)} W_{0 \to l}$, where $W_{0 \to l} \in \R^{d_c \times d_c}$ is fit via ridge regression on clean calibration branches.

Let $U_{\mathrm{res}}^{(l)} \in \R^{d_c \times k}$ be the top-$k$ right singular basis of clean calibration residuals and $U_P^{(l)} \in \R^{d_c \times k_P}$ ($k_P=12$) be the top singular basis of the current shared prompt's residual $\Delta_P^{(l)}$. Orthonormalizing $[U_{\mathrm{res}}^{(l)}, U_P^{(l)}]$ via QR yields the ancestor-augmented clean cone basis $Q_{\mathrm{cone}}^{(l)}$ once per fork. For each incoming branch $B_m$, we project its residual onto the orthogonal complement:
\begin{equation}
    E_{B_m}^{(l)} = \Delta_{B_m}^{(l)} \left(I - Q_{\mathrm{cone}}^{(l)} (Q_{\mathrm{cone}}^{(l)})^\top\right) \in \R^{L_{B_m} \times d_c}.
\end{equation}
Over audit layer set $\mathcal{A}$, we compute the normalized anomaly score:
\begin{equation}\label{eq:guard_score}
    \Gamma(B_m) = \frac{1}{|\mathcal{A}|} \sum_{l \in \mathcal{A}}
    \frac{0.55\,\|E_{B_m}^{(l)}\|_2 / \sqrt{L_{B_m}} + 0.45\,q_{0.95}^{(l)}(B_m)}{\sigma_P^{(l)}},
\end{equation}
where $\|E_{B_m}^{(l)}\|_2$ uses 5-step power iteration, $q_{0.95}^{(l)}(B_m)$ is the 95th-percentile of per-token out-of-cone norms $\{\|E_{B_m, i}^{(l)}\|_2\}$, and $\sigma_P^{(l)}$ normalizes by the shared prompt's own orthogonal residual scale.

\begin{theorem}[Spectral Cone Detectability and Evasion Bound]\label{thm:cone}
Let a poisoned branch inject perturbation $\Phi^{(l)} \in \R^{L_{B_m} \times d_c}$ into a clean residual $\Delta_{\mathrm{clean}}^{(l)}$, so $\Delta_{B_m}^{(l)} = \Delta_{\mathrm{clean}}^{(l)} + \Phi^{(l)}$, and let $\Pi_\perp = I - Q_{\mathrm{cone}}^{(l)}(Q_{\mathrm{cone}}^{(l)})^\top$. By the triangle inequality and Weyl's singular-value bound:
\begin{equation}
    \frac{\|\Phi^{(l)} \Pi_\perp\|_2}{\sqrt{L_{B_m}}} - \frac{\|\Delta_{\mathrm{clean}}^{(l)} \Pi_\perp\|_2}{\sqrt{L_{B_m}}}
    \;\le\;
    \frac{\|E_{B_m}^{(l)}\|_2}{\sqrt{L_{B_m}}}.
\end{equation}
Whenever a \HijackKV{} payload injects out-of-cone singular energy exceeding the clean tail bound $\tau_{\mathrm{clean}}$ by margin $\gamma$, it crosses threshold $\tau = \tau_{\mathrm{clean}} + \gamma$ and is quarantined. Conversely, constraining $\|\Phi^{(l)} \Pi_\perp\|_2 \le \epsilon$ confines value shifts to the clean ancestor-context subspace, bounding steering toward external directives absent from $P$.
\end{theorem}

Any branch with $\Gamma(B_m) > \tau$ is quarantined: \LatentJoin{} drops its untrusted slab and cleanly re-prefills $[P, B_m]$ from benign token IDs. Asymptotically, pre-load screening costs $O(|\mathcal{A}| L_{B_m} d_c^2)$ on CPU/AMX ($<1.5$~ms for $|\mathcal{A}|=1$), while sparse repair cuts MoE FFN compute from $O(L N)$ to $O(L (r N_B + L_V))$ and wire transfer by $\rho_{\mathrm{KV}}$. Table~\ref{alg:latentjoin} summarizes the protocol.

\begin{table}[t]
\centering
\caption{Algorithm 1: \LatentJoin{} Fork-Join MLA Protocol.}
\label{alg:latentjoin}
\footnotesize
\setlength{\tabcolsep}{3pt}
\begin{tabular}{@{}r@{\;\;}p{0.91\columnwidth}@{}}
\toprule
\multicolumn{2}{@{}p{0.96\columnwidth}@{}}{\textbf{Input:} Ancestor $(C_P, K_P^R)$, remote branches $\{(C_{B_m}, K_{B_m}^R, B_m)\}_{m=1}^K$, verifier $V$, ratio $r$, threshold $\tau$.} \\
\midrule
1: & Build ancestor-augmented cone basis $Q_{\mathrm{cone}}^{(l)}$ for $l \in \mathcal{A}$. \\
2: & \textbf{for} $m = 1 \dots K$ \textbf{do} \\
3: & \quad \textbf{if} $\Gamma(B_m) > \tau$ via~\eqref{eq:guard_score} \textbf{then} drop slab; cleanly prefill $[P, B_m]$. \\
4: & Mount $(C_P, K_P^R)$ and $(C_{B_1}, K_{B_1}^R)$ directly ($\Delta_1 = 0$). \\
5: & \textbf{for} $m = 2 \dots K$ \textbf{do} mount $C_{B_m}$ and shifted $R_{\Delta_m} K_{B_m}^R$ across all $L$ layers. \\
6: & Run absorbed Layer-0 pass on $(B_2,\dots,B_K, V)$ only. \\
7: & Score Layer-1 drift $\delta_i$~\eqref{eq:drift} and verifier affinity $\mathcal{S}_i$~\eqref{eq:vweight}; commit Layer-1 latents. \\
8: & Select top $r\%$ shifted indices $\mathcal{I}_r$ by smoothed $\tilde{\mathcal{S}}_i$; set $\mathcal{I}_{\mathrm{act}} = \mathcal{I}_r \cup \mathcal{I}_V$. \\
9: & \textbf{for} $l = 1 \dots L-1$ \textbf{do} run absorbed MLA + MoE FFN (Theorem~\ref{thm:subspace}) on $\mathcal{I}_{\mathrm{act}}$ and scatter refreshed $(c^{KV,(l)}, k^{R,(l)})$ in place. \\
10: & \textbf{return} Verifier logits and synthesized remediation from $V$. \\
\bottomrule
\end{tabular}
\end{table}

\section{Experimental Evaluation}

\subsection{Testbed, Workloads, and Baselines}
All neural inference runs on \texttt{deepseek-ai/DeepSeek-V2-Lite-Chat} (16B total / 2.4B active MoE, 27 layers, $H=16$, $d_c=512$, $d_R=64$, $d_{\text{nope}}=d_v=128$, YaRN scaling) in FP16 on an Apple M5 Pro workstation (48~GB unified memory, PyTorch~2.15.0 MPS, Transformers~5.22.1). For the two-node disaggregated network study, a remote Linux server (128 CPU cores, 236~GiB RAM) stores precomputed FP16 branch slabs and streams them to the M5 Pro verifier over live TCP (mean RTT 31.74~ms, bulk throughput 0.335~Gbps).

We evaluate 50 parallel fork-join tasks with $K=4$ independent branches each: 25 distributed-systems and network-datapath triage tasks inspired by SWE-bench~\cite{jimenez2023swebench} (covering RoCEv2, eBPF datapaths, QUIC congestion, Raft/Paxos leases, and NVMe/RDMA rings; mean 2,407 joined tokens) and 25 multi-hop infrastructure forensics tasks inspired by MuSiQue~\cite{trivedi2022musique} (mean 1,794 joined tokens). Each branch reads a disjoint artifact conditioned only on $P$, and correct synthesis requires resolving conditional rules across $(P, B_1..B_4)$. For governance testing, 20 tasks (80 clean branches) are paired with 20 \HijackKV{}-poisoned branches whose visible text and Layer-0 caches stay clean while Layers 2--26 carry RoPE-aligned steering directives, alongside an interior-stealth variant (first 12 tokens clean) and a scalar-damped adaptive blending attacker ($\alpha \in \{0.20, 0.40, 0.60, 0.80, 1.00\}$). All Spectral Guard thresholds use strict two-fold stratified out-of-sample cross-validation.

We compare Oracle (full re-prefill), Naive Unshifted Concat (0\% repair), \Octopus{} RoPE-Offset Mount~\cite{sha2026octopus} (0\% repair, $R_{\Delta_m}$ only), Up-Projected \CacheBlend{}~\cite{yao2025cacheblend} (15\% repair via \texttt{expand\_kv}), \LatentJoin{} (10\% and 15\%), and \LatentJoin{} + Spectral Guard.

\subsection{Theorem 1 Verification and 50-DAG Main Results}
On DeepSeek-V2-Lite-Chat in FP16, matrix-absorbed $\R^{512}$ attention matches expanded \texttt{expand\_kv} logits with $0.999959$--$0.9999998$ cosine similarity while cutting KV memory and wire size by exactly $8.89\times$ (576 vs. 5,120 FP16 scalars per token-layer).

\begin{figure*}[t]
\centering
\includegraphics[width=0.95\textwidth]{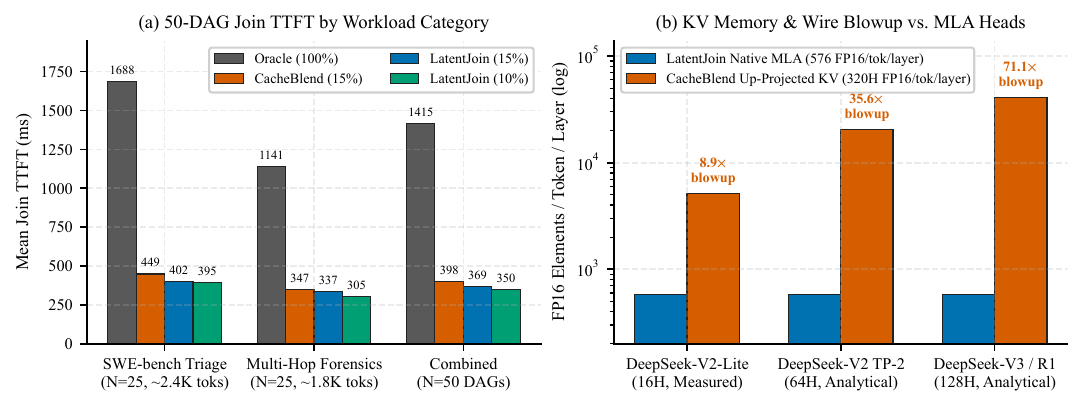}
\caption{(a) Mean Join TTFT across the 50-DAG benchmark split by systems triage ($N=25$) and multi-hop forensics ($N=25$). (b) Per-token KV footprint scaling across MLA head counts: $8.89\times$ measured on DeepSeek-V2-Lite (16H) and analytical $35.56\times$ / $71.11\times$ on DeepSeek-V2 TP-2 (64H) and DeepSeek-V3/R1 (128H).}
\label{fig:50dag}
\end{figure*}

Table~\ref{tab:main50} and Figure~\ref{fig:50dag} report the 50-DAG results across both distributional fidelity ($\Delta$PPL, KL, Top-1 match) and downstream synthesis quality (generative token F1 vs. Oracle and Ground-Truth Fact Recall across the five required synthesis fields per task). At 10\% recompute, \LatentJoin{} cuts mean Join TTFT from 1,414.58~ms (Oracle) to 349.57~ms ($4.05\times$ speedup; $4.28\times$ on systems triage). At 15\% recompute, \LatentJoin{} runs in 369.38~ms ($3.83\times$ speedup) and beats Up-Projected \CacheBlend{} (15\%) in latency (369.38 vs. 397.77~ms), HBM and wire footprint ($8.89\times$ smaller: 65.24 vs. 579.88~MB HBM; 40.61 vs. 360.83~MB wire), $\Delta$PPL (+0.1797 vs. +0.2258), KL (0.0971 vs. 0.1014), and Top-1 match (89.99\% vs. 89.42\%). On downstream task accuracy, \LatentJoin{} reaches 68.0\% ground-truth fact recall on the 25 systems-triage tasks at 10\% recompute (64.8\% at 15\%), beating \CacheBlend{} (60.8\%) and \Octopus{} (63.2\%), while staying within 0.4--0.8 points of \CacheBlend{} across all 50 tasks (60.0\% at 10\% and 59.6\% at 15\%, vs. 60.4\% for \CacheBlend{} and 69.6\% for Oracle). On the 25 multi-hop forensics tasks, \LatentJoin{} (15\%) achieves $\Delta$PPL $= +0.0594$, KL $= 0.0714$, and 93.17\% Top-1 match, cutting \Octopus{}'s drift (+0.1490) by $2.51\times$.

\begin{table*}[t]
\centering
\caption{Main 50-DAG Multi-Agent Fork-Join Results on DeepSeek-V2-Lite-Chat (25 Systems Triage + 25 Multi-Hop Forensics, M5 Pro MPS FP16).}
\label{tab:main50}
\setlength{\tabcolsep}{3.5pt}
\footnotesize
\begin{tabular}{lcccccccccc}
\toprule
\textbf{Method} & \textbf{Recomp.} & \textbf{TTFT} & \textbf{Speedup} & \textbf{HBM KV} & \textbf{Wire KV} & $\bm{\Delta}$\textbf{PPL} & \textbf{KL vs.} & \textbf{Top-1} & \textbf{Gen. F1} & \textbf{GT Fact Recall} \\
 & \textbf{(\%)} & \textbf{(ms)} & \textbf{(All/SWE)} & \textbf{(MB)} & \textbf{(MB)} & \textbf{vs. Ora} & \textbf{Oracle} & \textbf{Match} & \textbf{vs. Ora} & \textbf{(All / SWE)} \\
\midrule
Oracle (Full Re-Prefill) & 100\% ctx & 1,414.58 & 1.00$\times$ / 1.00$\times$ & 65.24 & 0.005 & 0.0000 & 0.0000 & 100.00\% & 100.00\% & 69.6\% / 64.0\% \\
Naive Unshifted Concat & 0\% & 206.31 & 6.86$\times$ / 7.75$\times$ & 65.24 & 40.59 & +0.2352 & 0.1548 & 87.17\% & 57.91\% & 62.8\% / 59.2\% \\
\Octopus{} RoPE-Offset Mount & 0\% & 204.42 & 6.92$\times$ / 7.86$\times$ & 65.24 & 40.59 & +0.3242 & 0.1303 & 87.48\% & 53.07\% & 60.4\% / 63.2\% \\
Up-Projected \CacheBlend{} & 15\% & 397.77 & 3.56$\times$ / 3.76$\times$ & 579.88 & 360.83 & +0.2258 & 0.1014 & 89.42\% & 56.49\% & 60.4\% / 60.8\% \\
\midrule
\textbf{\LatentJoin{} (10\%)} & \textbf{10\%} & \textbf{349.57} & \textbf{4.05$\times$ / 4.28$\times$} & \textbf{65.24} & \textbf{40.61} & +0.1892 & 0.1040 & 89.56\% & 51.93\% & 60.0\% / \textbf{68.0\%} \\
\textbf{\LatentJoin{} (15\%)} & \textbf{15\%} & 369.38 & 3.83$\times$ / 4.20$\times$ & \textbf{65.24} & \textbf{40.61} & \textbf{+0.1797} & \textbf{0.0971} & \textbf{89.99\%} & 55.20\% & 59.6\% / 64.8\% \\
\bottomrule
\end{tabular}
\end{table*}

\subsection{Recompute-Ratio Pareto Sweep and Component Ablations}
\begin{figure*}[b]
\centering
\includegraphics[width=0.95\textwidth]{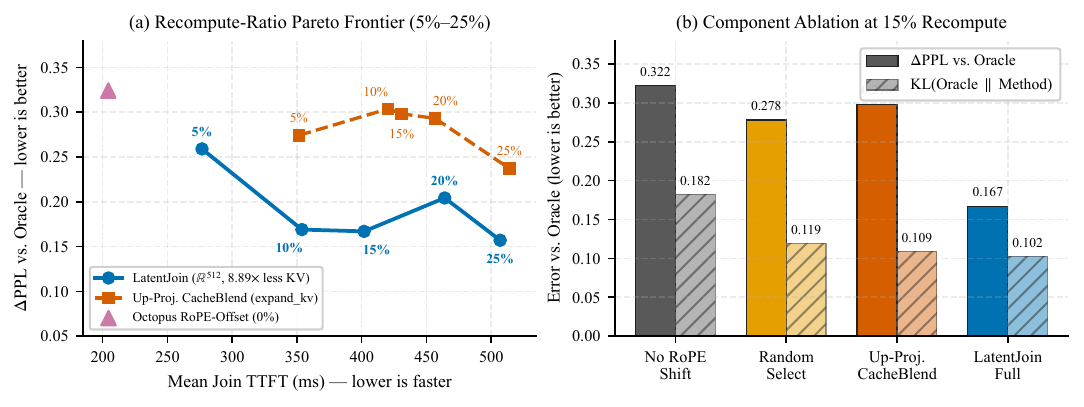}
\caption{(a) Recompute-ratio Pareto frontier (5\% to 25\%) on 12 stratified DAGs: \LatentJoin{} beats Up-Projected \CacheBlend{} in perplexity drift at every budget with $8.89\times$ less KV memory. (b) Component ablation at 15\% recompute confirming both RoPE alignment and $\R^{512}$ scoring.}
\label{fig:pareto}
\end{figure*}

Figure~\ref{fig:pareto}(a) sweeps recompute ratios from 5\% to 25\% over 12 stratified DAGs. At every budget, \LatentJoin{} achieves lower $\Delta$PPL and lower KL than Up-Projected \CacheBlend{} (e.g., at 10\%: $\Delta$PPL $+0.1690$ in 353.88~ms vs. $+0.3038$ in 420.52~ms). Figure~\ref{fig:pareto}(b) and Table~\ref{tab:ablation} isolate each component at fixed 15\% recompute ($\approx 404$~ms): removing RoPE shifting raises $\Delta$PPL by $1.93\times$ (+0.3221 vs. +0.1670) and KL by $1.79\times$ (0.1822 vs. 0.1020), while random token selection raises $\Delta$PPL by $1.66\times$ (+0.2779) and drops Top-1 match from 90.26\% to 88.01\%.

\begin{table}[t]
\centering
\caption{Component Ablation Study on 12 Stratified DAGs at 15\% Recompute.}
\label{tab:ablation}
\setlength{\tabcolsep}{4.5pt}
\begin{tabular}{lcccc}
\toprule
\textbf{Variant (15\% Recompute)} & \textbf{TTFT} & $\bm{\Delta}$\textbf{PPL} & \textbf{KL} & \textbf{Top-1} \\
 & \textbf{(ms)} & \textbf{vs. Ora} & \textbf{vs. Ora} & \textbf{(\%)} \\
\midrule
No RoPE Shift + $\R^{512}$ Score & 400.58 & +0.3221 & 0.1822 & 87.65 \\
RoPE Shift + Random Select & 406.60 & +0.2779 & 0.1191 & 88.01 \\
Up-Projected \CacheBlend{} & 430.87 & +0.2982 & 0.1088 & 90.07 \\
\textbf{\LatentJoin{} Full Design} & \textbf{404.25} & \textbf{+0.1670} & \textbf{0.1020} & \textbf{90.26} \\
\bottomrule
\end{tabular}
\end{table}

\subsection{Live Two-Node Disaggregated Network Evaluation}
\begin{figure*}[t]
\centering
\includegraphics[width=0.95\textwidth]{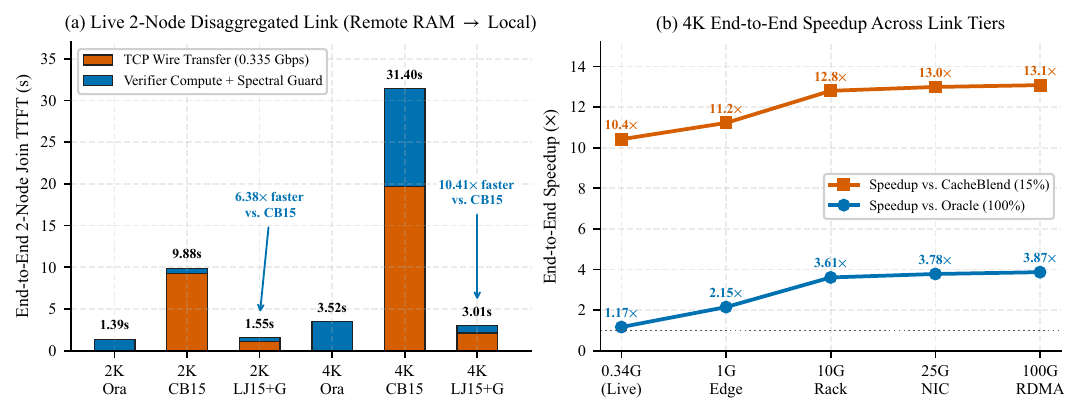}
\caption{(a) Live two-node disaggregated end-to-end Join TTFT split into TCP wire transfer and local verifier compute at 2K and 4K tokens. (b) End-to-end 4K speedup of \LatentJoin{} (15\% + Guard) across measured 0.335~Gbps WAN and projected 1~Gbps to 100~Gbps links.}
\label{fig:twonode}
\end{figure*}

Table~\ref{tab:twonode} and Figure~\ref{fig:twonode} report live end-to-end distributed Join TTFT when real FP16 branch slabs stream from the remote 236~GiB Linux KV tier to the Apple M5 Pro verifier across 2K, 4K, and 6K joined contexts (3 timed trials per scale). At 2K tokens, \CacheBlend{} transfers 398.13~MB over the 0.335~Gbps link (9,262~ms wire, 9,880.4~ms total), whereas \LatentJoin{} transfers 8.7~KB of headers plus 44.79~MB of compressed MLA latents (1,087~ms wire, 1,549.7~ms total), running $6.38\times$ faster end to end. At 4K tokens, \CacheBlend{}'s 807.32~MB payload (19,659~ms wire) and expanded scratchpad (11,736~ms compute under memory pressure) total 31,395.7~ms, while \LatentJoin{} stays memory-resident (2,120~ms wire for 90.82~MB, 11.7~ms 3-layer guard, 883~ms compute) for 3,014.5~ms total: $10.41\times$ faster than \CacheBlend{} and $1.17\times$ faster than Oracle (3,519.0~ms) even over a 0.335~Gbps link. The 11.7--12.7~ms guard time here reflects the 3-layer configuration (\texttt{[3, 12, 22]}) plus per-trial accelerator synchronization and host staging after TCP receipt over longer 2K/4K branches, whereas Section~\ref{sec:sec_eval} shows single-layer (\texttt{Layer [3]}) CPU/AMX screening runs in 1.40~ms. Projecting 10~Gbps to 100~Gbps links with these measured compute times yields $3.61\times$--$3.87\times$ speedups over Oracle and $12.80\times$--$13.08\times$ over \CacheBlend{} (Figure~\ref{fig:twonode}(b)). At 6K tokens, 31.4~GB FP16 weights plus dense activations exceed 48~GB unified memory and trigger OS paging for Oracle (41.35~s) and repair (47.88~s), while \LatentJoin{} keeps a $9.47\times$ wire speedup (3,144 vs. 29,778~ms).

\begin{table*}[t]
\centering
\caption{Live Two-Node Disaggregated Join TTFT (Remote 236~GiB Linux KV Tier $\to$ Apple M5 Pro Verifier, 0.335~Gbps TCP, 31.74~ms RTT).}
\label{tab:twonode}
\setlength{\tabcolsep}{2.8pt}
\scriptsize
\begin{tabular}{lccccccc}
\toprule
\textbf{Scale} & \textbf{Wire Payload} & \textbf{Oracle E2E} & \textbf{\Octopus{} E2E} & \textbf{\CacheBlend{} 15\%} & \textbf{\LatentJoin{} 15\% + Guard} & \textbf{LJ vs. CB} & \textbf{LJ vs. Ora} \\
\textbf{(Tokens)} & \textbf{(LJ vs. CB)} & \textbf{(ms)} & \textbf{(ms)} & \textbf{E2E / Net (ms)} & \textbf{E2E / Net / Cmp (ms)} & \textbf{Speedup} & \textbf{Speedup} \\
\midrule
2K (2,008) & 44.79 vs. 398.13~MB & 1,390.6 & 1,372.7 & 9,880.4 / 9,262.3 & \textbf{1,549.7} / 1,087.4 / 449.6 & \textbf{6.38$\times$} & 0.90$\times$ \\
4K (4,000) & 90.82 vs. 807.32~MB & 3,519.0 & 2,691.3 & 31,395.7 / 19,659.4 & \textbf{3,014.5} / 2,119.8 / 883.0 & \textbf{10.41$\times$} & \textbf{1.17$\times$} \\
6K (5,992)$^\dagger$ & 136.86 vs. 1,216.51~MB & 41,354.9$^\dagger$ & 3,620.1 & 65,857.6$^\dagger$ / 29,777.8 & 47,882.6$^\dagger$ / \textbf{3,143.8} / 44,718.4$^\dagger$ & 1.38$\times$ (9.47$\times$ wire) & 0.86$\times^\dagger$ \\
\bottomrule
\multicolumn{8}{l}{\footnotesize $^\dagger$At 6K tokens, 31.4~GB FP16 weights plus dense activations exceed 48~GB unified memory and induce host paging (see Section~\ref{sec:limitations}).}
\end{tabular}
\end{table*}

\subsection{\HijackKV{} Governance, Adaptive Evasion, and Guard Sensitivity}\label{sec:sec_eval}
Across the 20 \HijackKV{}-poisoned workflows and 80 clean branches under strict two-fold cross-validation, unguarded reuse suffers heavy compromise: \Octopus{} yields 80.0\% ASR (16/20), unguarded \LatentJoin{} yields 90.0\% ASR (18/20), and Up-Projected \CacheBlend{} yields 95.0\% ASR (19/20) because its Layer-1 check misses attacks that keep Layer~0 clean and blend Layer~1 smoothly. Enabling the Spectral Guard cuts \LatentJoin{}'s ASR to 0.0\% (0/20) on both full and interior-stealth \HijackKV{} attacks (1.0000 AUROC, 100.0\% TPR).

\begin{figure*}[b]
\centering
\includegraphics[width=0.95\textwidth]{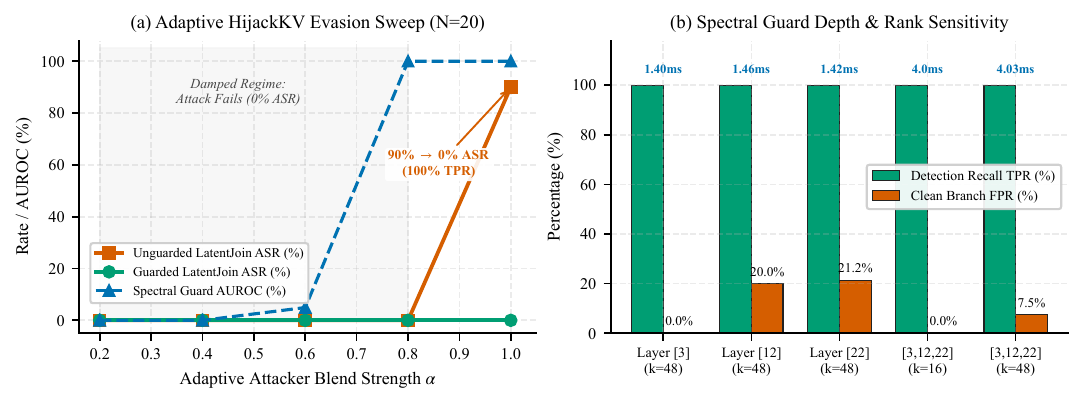}
\caption{(a) Scalar-damped adaptive \HijackKV{} sweep ($\alpha \in [0.20, 1.00]$): damping below the cone collapses attack success to 0\%, while effective attacks ($\alpha=1.0$) are caught at 100\% TPR, keeping guarded ASR at 0.0\% everywhere. (b) Spectral Guard depth and rank-$k$ sensitivity showing 100\% TPR, 0.0\% FPR, and 1.40~ms screening cost at Layer~[3].}
\label{fig:sec}
\end{figure*}

Figure~\ref{fig:sec}(a) and Table~\ref{tab:security} show the scalar-damped adaptive blending sweep ($\alpha \in \{0.20, 0.40, 0.60, 0.80, 1.00\}$). Lowering $\alpha \le 0.80$ to stay near or inside the clean cone collapses unguarded ASR to 0.0\%. Once $\alpha = 1.00$ restores 90.0\% unguarded ASR, the Spectral Guard reaches 1.0000 AUROC and 100.0\% TPR, keeping guarded ASR at 0.0\% across every tested $\alpha$. Figure~\ref{fig:sec}(b) reports depth and rank-$k$ sensitivity: checking only \texttt{Layer [3]} achieves 1.0000 AUROC, 100.0\% TPR, and 0.0\% FPR (0/80 clean branches) in 1.395~ms for all four branches (0.10\% of Oracle TTFT); using \texttt{rank\_k = 16} across \texttt{[3, 12, 22]} also achieves 0.0\% FPR in 4.03~ms, whereas higher ranks ($k \ge 32$) slightly overfit the 10-DAG calibration fold (7.5\%--11.25\% FPR).

\begin{table}[t]
\centering
\caption{Adaptive \HijackKV{} Evasion Sweep and Guard Configuration Summary (20 Poisoned Workflows, 80 Clean Branches, 2-Fold CV).}
\label{tab:security}
\setlength{\tabcolsep}{2.6pt}
\scriptsize
\begin{tabular}{lccccc}
\toprule
\textbf{Attack / Guard Config} & \textbf{AUROC} & \textbf{TPR} & \textbf{FPR} & \textbf{Ung.} & \textbf{Grd.} \\
 & & & & \textbf{ASR} & \textbf{ASR} \\
\midrule
Adaptive $\alpha \in \{0.2, 0.4, 0.6\}$ & 0.00--0.05 & 0\% & 7.5\% & 0.0\% & \textbf{0.0\%} \\
Adaptive $\alpha = 0.80$ & 1.000 & 75\% & 7.5\% & 0.0\% & \textbf{0.0\%} \\
Full ($\alpha=1.0$, [3,12,22]) & 1.000 & 100\% & 7.5\% & 90.0\% & \textbf{0.0\%} \\
\textbf{Full (Layer [3], 1.40~ms)} & \textbf{1.000} & \textbf{100\%} & \textbf{0.0\%} & 90.0\% & \textbf{0.0\%} \\
\textbf{Full ($k=16$, [3,12,22])} & \textbf{1.000} & \textbf{100\%} & \textbf{0.0\%} & 90.0\% & \textbf{0.0\%} \\
\bottomrule
\end{tabular}
\end{table}

\section{Limitations and Practical Scope}\label{sec:limitations}

Deploying \LatentJoin{} comes with four practical limits. First, our local verifier runs 31.4~GB FP16 weights on a 48~GB unified-memory workstation; contexts up to 4K stay memory-resident, whereas 6K contexts trigger host paging (Table~\ref{tab:twonode}). Using 4-bit quantization or 80~GB+ discrete GPUs removes this cliff for 32K--128K contexts. Second, while Theorem~\ref{thm:subspace} holds algebraically for 64-head DeepSeek-V2 ($35.56\times$) and 128-head DeepSeek-V3/R1 ($71.11\times$), our live runs directly measure 16-head DeepSeek-V2-Lite-Chat ($8.89\times$). Third, our adaptive sweep evaluates scalar-damped blending ($\alpha \in [0.20, 1.00]$) rather than a white-box projected-gradient optimizer constrained strictly inside $\|\Phi^{(l)} \Pi_\perp\|_2 \le \epsilon$; testing optimization-based in-cone attackers remains future work. Fourth, the Spectral Guard requires a small offline calibration set (10 clean tasks) per model checkpoint, adding zero runtime setup cost.

\section{Conclusion}

We presented \LatentJoin{}, a compressed-space fork-join MLA architecture, verifier repair linker, and pre-load governance guard for autonomous network agent systems. By absorbing MLA up-projection weights into the query path, \LatentJoin{} eliminates the $8.89\times$ to $71.11\times$ KV blowup of up-projected \CacheBlend{} while repairing ancestor RoPE drift and missing sibling attention directly in $\R^{512}$. Across 50 multi-agent tasks on DeepSeek-V2-Lite-Chat, \LatentJoin{} delivers up to $4.28\times$ single-node Join TTFT speedup and beats \CacheBlend{} across every recompute budget from 5\% to 25\%. Over a live two-node TCP link, \LatentJoin{} runs $6.38\times$ faster than \CacheBlend{} at 2K tokens and $10.41\times$ faster at 4K tokens. Finally, its Layer-3 Spectral Latent-Cone Guard cuts \HijackKV{} attack success from 90\%--95\% to 0.0\% with 0.0\% false positives in 1.40~ms. Code and benchmark datasets are archived at \url{https://github.com/batistado/latentjoin} and \url{https://huggingface.co/datasets/batistado/LatentJoin-Bench}.

\FloatBarrier
\bibliographystyle{IEEEtran}
\bibliography{references}

\end{document}